\documentclass[journal]{IEEEtran}
\usepackage{iftex}
\ifXeTeX
\expandafter\def\csname ver@times.sty\endcsname{}%
\expandafter\def\csname ver@mathptmx.sty\endcsname{}%
\usepackage{fontspec}%
\DeclareFontFamily{OT1}{cmss}{}%
\DeclareFontShape{OT1}{cmss}{m}{n}{<->ssub*cmr/m/n}{}%
\AtBeginDocument{\providecommand{\IEEEPARstart}[2]{}\renewcommand{\IEEEPARstart}[2]{%
  \par\noindent
  \setbox0=\hbox{H}%
  \setbox2=\hbox{\resizebox{!}{\dimexpr\baselineskip+\ht0\relax}{#1}\kern0.16em}%
  \hangindent=\wd2\hangafter=-2%
  \llap{\raisebox{-\baselineskip}[0pt][0pt]{\box2}}%
  {\scshape\MakeLowercase{#2}}}}
\fi
\usepackage{graphicx}
\usepackage{amsmath}
\usepackage{amssymb}
\usepackage{booktabs}
\usepackage{multirow}
\usepackage{array}
\usepackage{algorithm}
\usepackage{algorithmic}
\usepackage{cite}
\usepackage{xcolor}

\DeclareMathAlphabet{\mathbf}{OT1}{cmr}{bx}{n}

\title{ViViTac: A Gripper with Vision, Vibration, and \\
Tactile Sensing for Operating Hinged Tools}

\author{Junhao~Gong,~\IEEEmembership{Graduate~Student~Member,~IEEE,} Hourong~Huang, Chuqiao~Lyu,
  Shoujie~Li,~\IEEEmembership{Member,~IEEE,} Xiaojun~Liang,~\IEEEmembership{Member,~IEEE,}
  and~Wenbo~Ding,~\IEEEmembership{Member,~IEEE}%
  \thanks{This work was supported in part by the National Key R\&D Program of China under Grant 2024YFB3816000, in part by the National Natural Science Foundation of China under Grant 52675026, and in part by the Shenzhen Science and Technology Program under Grants KJZD20240903100905008 and QNXMA20250701093320029. \textit{(Junhao Gong and Hourong Huang contributed equally to this work.) (Corresponding authors: Shoujie Li; Xiaojun Liang; Wenbo Ding.)}}%
  \thanks{Junhao Gong, Hourong Huang, Chuqiao Lyu, Shoujie Li, and Wenbo Ding are with Shenzhen International Graduate School, Tsinghua University, Shenzhen 518055, China (e-mail: lsj20@mails.tsinghua.edu.cn; ding.wenbo@\allowbreak sz.tsinghua.edu.cn).}%
  \thanks{Junhao Gong and Xiaojun Liang are with Peng Cheng Laboratory, Shenzhen 518055, China (e-mail: liangxj@pcl.ac.cn).}%
  \thanks{Shoujie Li is also with the School of Mechanical and Aerospace Engineering, Nanyang Technological University, Singapore 639956.}%
}

\begin{document}
\bstctlcite{IEEEexample:BSTcontrol}

\maketitle
\pagestyle{plain}\thispagestyle{plain}

\begin{abstract}
Operating unfixtured hinged tools such as scissors and pliers requires driving rotating handles while tracking tool geometry, lever arm, and stroke progress. This article presents ViViTac, a linear-drive multimodal gripper that actuates hinged tools through compliant fork slots and senses them inside its fingers. Reflective films split each camera frame into two tactile pad views and one visual view, while a PCB-mounted microphone records structure-borne vibration. After pickup, paired visual views identify the tool, and tactile probing estimates handle length for a planar hinge model. During each closure, vibration sensing detects the cut event to stop the stroke and set the next advance and turning center. Across five scissors, ViViTac achieved 98.1\% test identification accuracy, 1.11~mm mean absolute error in handle length, and 69/70 cut detections with 0/80 false triggers. Across 50 eight-layer cutting trials per configuration, ViViTac reached 88\% success versus at most 18\% without vision, tactile probing, or vibration. Handle-length error was 2.55~mm across nine unseen tools, and the same grasp and rotation law drove straight-handled pliers to unscrew a nut.
\end{abstract}


\section{Introduction}
\label{sec:intro}

\IEEEPARstart{H}{inged} hand tools such as scissors and pliers convert small handle motion into strong jaw motion about a pivot. A robot that picks up and operates these tools without fixtures supports flexible manufacturing, laboratory work, and disassembly~\cite{qin2022tooluse,mykhailyshyn2026artis}. Unlike rigid tools whose working points stay fixed relative to the grasp~\cite{fang2020tog}, hinged tools move their handles along arcs about a moving pivot. Closed-loop operation therefore depends on three quantities that vary across time scales. Jaw geometry differs across tools, the pivot lever arm shifts with each pickup, and the jaw width at each cut event changes from stroke to stroke.

\begin{figure}[t]
  \centering
  \includegraphics[width=\columnwidth]{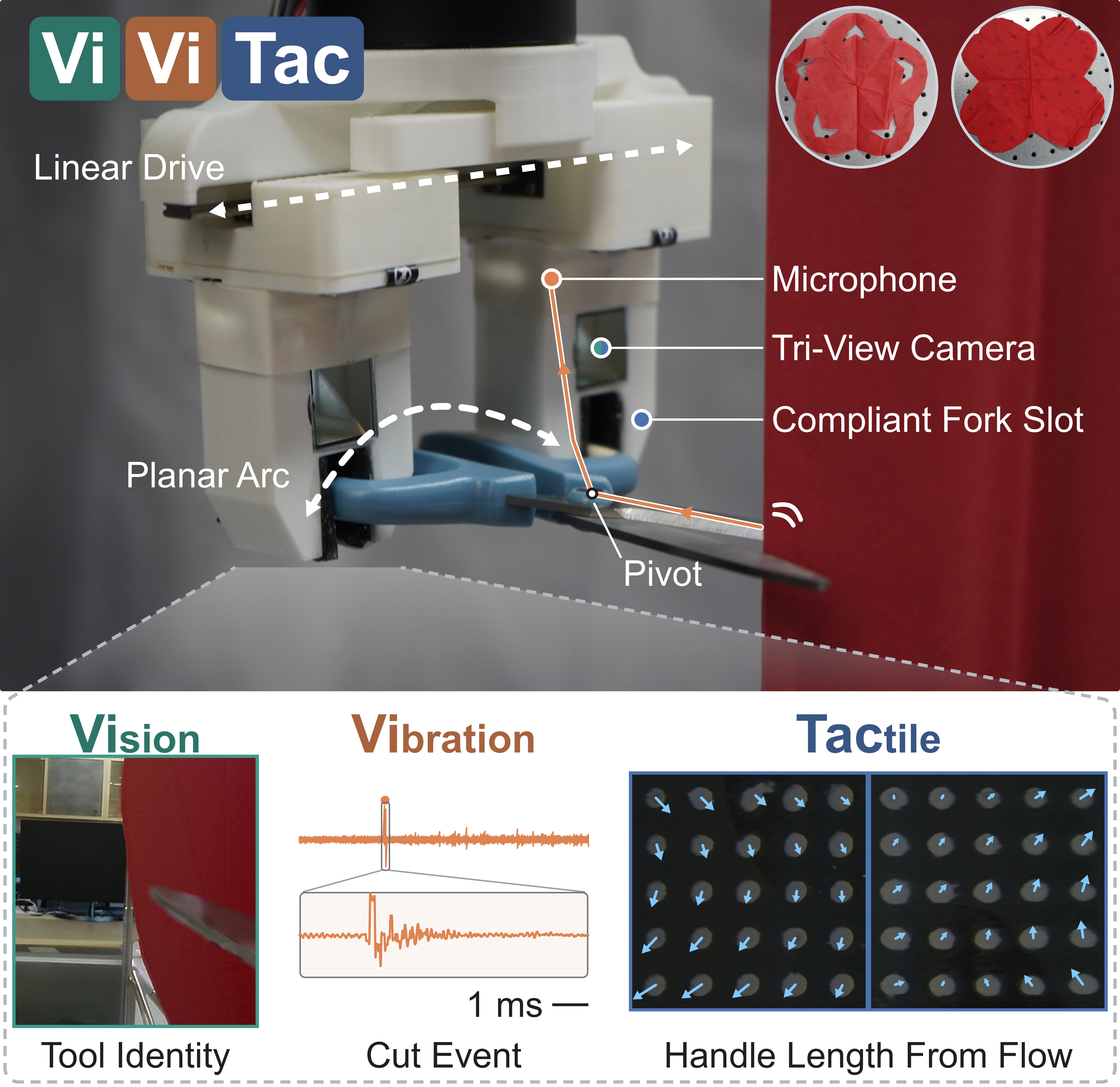}
  \caption{ViViTac operating scissors, with paper cutouts (top right) and in-finger vision, vibration, and tactile flow (bottom). Dashed arrows mark the linear drive and planar handle arc, and orange traces the vibration path.}
  \label{fig:Cover}
\end{figure}

\begin{figure*}[t]
    \centering
    \includegraphics[width=\textwidth]{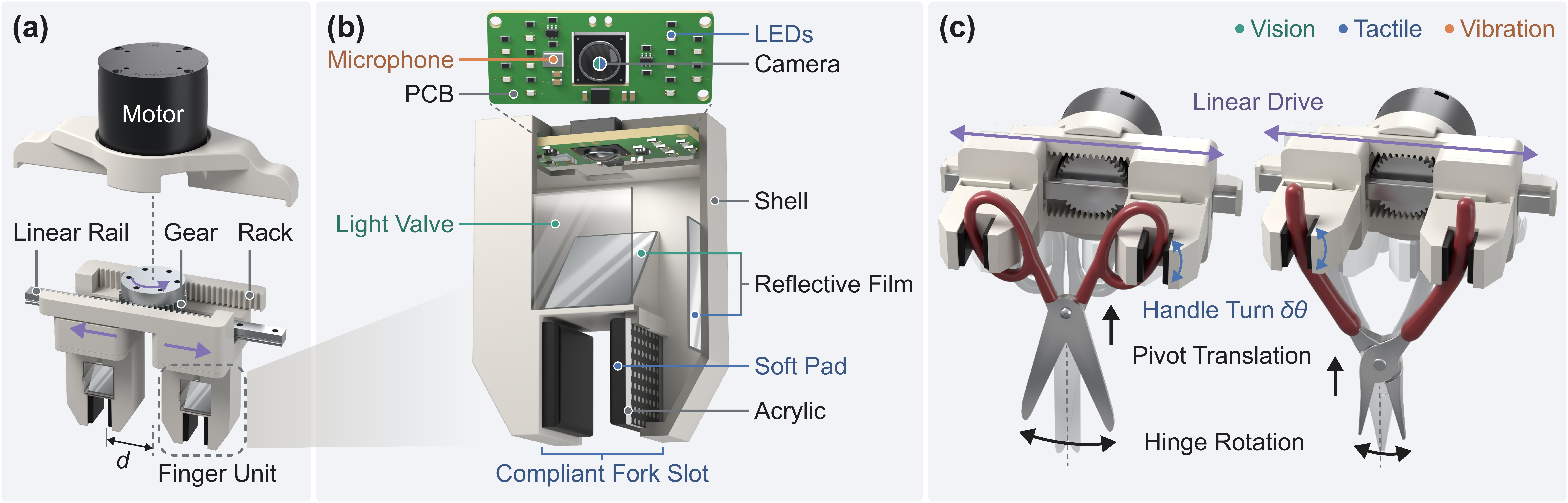}
    \caption{Mechatronic structure of ViViTac. (a)~Exploded drive module and half-width $d$. (b)~Cutaway finger unit and its PCB. (c)~One linear drive rotates the hinge and shifts the pivot of scissors or pliers, while the slots allow handle turn $\delta\theta$. Label colors mark vision, tactile, and vibration components.}
    \label{fig:Structure}
\end{figure*}

Humans resolve these changes directly at the grasp. Before cutting, a brief test opening lets them feel how the handles turn about the pivot~\cite{lederman1987hand}. During a cut, vibration carried through the tool~\cite{miller2018sensing} marks cut completion as a discrete contact event~\cite{johansson2009coding}. A parallel gripper lacks both rotational compliance and these sensory cues. Its rigid jaws move linearly and resist handle rotation, while its encoder follows the same path in a cut and an empty closure. ScissorBot~\cite{lyu2024scissorbot} plans cuts from external point clouds with a single pair of scissors fixed to the robot. Dexterous hands follow handle rotation with many actuated finger joints~\cite{kim2021anthropomorphic}, and learned dexterous tool-use policies~\cite{yin2026mana,atar2026articulated,gupta2026grasptoact} require large sets of demonstrations or training runs. Sensing forceps~\cite{liu2024forceps} and machining tool holders~\cite{yau2024toolholder} measure contact forces accurately but need sensors built into the instrument or its mount.

Placing sensors inside robot fingers offers a general alternative. Vision-based tactile sensors such as GelSight~\cite{yuan2017gelsight} and TacTip~\cite{wardcherrier2018tactip} measure local contact deformation, and internal mirrors fold their optics into slim fingers~\cite{donlon2018gelslim,zhao2023svelte}. Recent designs add tactile and contact sensing to suction cups~\cite{liang2026octopus,gong2025flexicup}, palpation probes~\cite{fan2026palpation}, and compliant grippers~\cite{liang2025alltact}. Several devices share one camera between tactile and external visual views through transparent skins~\cite{yamaguchi2016fingervision}, switched lighting~\cite{hogan2021sts}, side windows~\cite{zhao2025polytouch}, or split image zones~\cite{gong2025flexicup}. Contact microphones inside fingers~\cite{liu2024maniwav,zhao2025polytouch} or end-effector housings~\cite{lee2025sonicboom} pick up vibration missed by external cameras, and multimodal policies combine these signals~\cite{li2022seehearfeel}. VibTac~\cite{athar2025vibtac} pairs a vision-based tactile finger with a microphone to detect snap-fit clicks during connector insertion. These finger sensors observe grasped objects or rigidly held tools, whereas unfixtured hinged tools also require following handle rotation, calibrating the moving pivot at each grasp, and detecting every cut.

This article presents ViViTac (Fig.~\ref{fig:Cover}), a multimodal gripper that drives and senses unfixtured hinged tools at their handles. Two linear-drive finger units (Fig.~\ref{fig:Structure}) form compliant fork slots whose marker-embedded soft pads shear and compress, letting linear motion rotate the handles about a free pivot while encoding lever geometry in pad deformation. Inside each unit, reflective films split one camera frame into two tactile views and one visual view behind a switched light valve. A PCB-mounted microphone inside the sealed shell records structure-borne vibration. Combining these cues across three time scales resolves tool identity after pickup, handle length once per grasp, and cut completion on every stroke.

The contributions of this article are as follows.
\begin{enumerate}
\item A linear-drive multimodal gripper integrating compliant fork slots, switched tri-view vision-tactile optics, and structure-borne vibration sensing within two finger units.
\item In-grasp hinge calibration from paired visual views and tactile probing, estimating handle length at 1.11~mm mean error on five scissors, 1.14~mm across varied grasps, and 2.55~mm across nine unseen tools.
\item Event-driven closed-loop cutting triggered by cutting vibration, reaching 88\% success across five scissors versus at most 18\% without vision, tactile probing, or vibration, and driving pliers with the same grasp and rotation law to unscrew a nut.
\end{enumerate}

\section{Mechatronic Design of ViViTac}
\label{sec:design}

\begin{table}[t]
  \centering
  \caption{Main Specifications of ViViTac}
  \label{tab:specs}
  \footnotesize
  \setlength{\tabcolsep}{4pt}
  \renewcommand{\arraystretch}{1.08}
  \begin{tabular*}{\columnwidth}{@{\extracolsep{\fill}}ll@{}}
    \toprule
    Item & Specification \\
    \midrule
    \multicolumn{2}{@{}l}{\textbf{Body}} \\
    \hspace{0.6em}Size & $156\times141\times66$~mm \\
    \hspace{0.6em}Mass & 545.5~g \\
    \hspace{0.6em}Fork-slot gap & 9.0~mm between pad faces, unloaded \\
    \midrule
    \multicolumn{2}{@{}l}{\textbf{Actuation and Transmission}} \\
    \hspace{0.6em}Actuation & 1~DoF, DM4310 brushless motor \\
    \hspace{0.6em}Transmission & Spur gear (module 1~mm, 35 teeth), 2 racks \\
    \hspace{0.6em}Guidance & 100-mm linear rail, one carriage per unit \\
    \hspace{0.6em}Half-width range & 21.3--60.0~mm \\
    \hspace{0.6em}Drive speed & Up to 20~mm/s per finger unit \\
    \hspace{0.6em}Closing force & 47~N \\
    \hspace{0.6em}Command rate & Up to 485~Hz over USB-CAN, 100~Hz in closed loop \\
    \midrule
    \multicolumn{2}{@{}l}{\textbf{Vision and Tactile Sensing}} \\
    \hspace{0.6em}Cameras & 2 IMX258, $120^\circ$ FOV, low-distortion \\
    \hspace{0.6em}Video & $1920\times1080$ pixels at 30~Hz \\
    \hspace{0.6em}Tactile pad & 4-mm 30:1 PDMS on 1-mm acrylic \\
    \hspace{0.6em}Markers & White dots, 1-mm diameter, 2-mm pitch \\
    \hspace{0.6em}Illumination & Dimmable internal LEDs, STM32 PWM \\
    \hspace{0.6em}Light valve & Window-mounted LCD, STM32 PWM clear/opaque \\
    \midrule
    \multicolumn{2}{@{}l}{\textbf{Vibration Sensing}} \\
    \hspace{0.6em}Microphones & 2 PCB-mounted ICS-43434 I2S, sealed in shells \\
    \hspace{0.6em}Acquisition & STM32, 2 I2S channels, 48~kHz, 16-bit, USB CDC \\
    \bottomrule
  \end{tabular*}
\end{table}

\subsection{Drive Module and Finger Units}
\label{sec:architecture}

\begin{figure}[t]
  \centering
  \includegraphics[width=\linewidth]{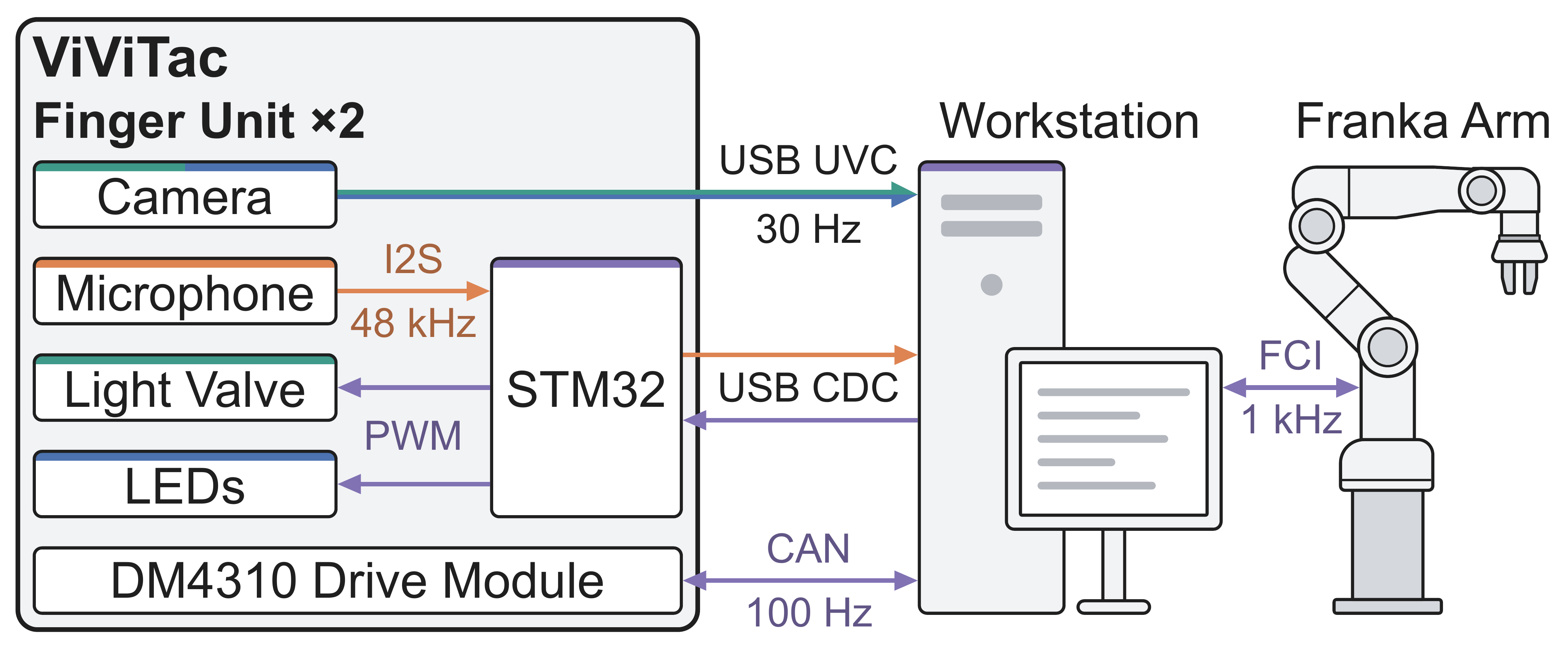}
  \caption{Electronics and communication architecture linking cameras, STM32, DM4310 motor, and robot arm to the workstation. Sensing colors follow Fig.~\ref{fig:Structure}, and purple marks control links.}
  \label{fig:control_arch}
\end{figure}

ViViTac comprises a central drive module and two identical finger units (Fig.~\ref{fig:Structure}(a), Table~\ref{tab:specs}), linked to the workstation and robot arm (Fig.~\ref{fig:control_arch}). Inside the drive module, a DM4310 brushless motor drives a 35-tooth spur gear between two opposing racks to move both units symmetrically along a 100-mm linear rail. The encoder measures half-width $d$ from ViViTac's centerline to either fork-slot center, and the workstation commands the motor at 100~Hz in closed loop.

In each finger unit (Fig.~\ref{fig:Structure}(b)), the lower rigid shell splits into two prongs lined with opposing soft pads to form a compliant fork slot around one handle wall. A printed circuit board (PCB) carrying the camera, LEDs, and microphone mounts inside the upper shell above the reflective films and light valve.

\subsection{Compliant Fork-Slot Grasp}
\label{sec:grasp}

\begin{figure}[t]
    \centering
    \includegraphics[width=\linewidth]{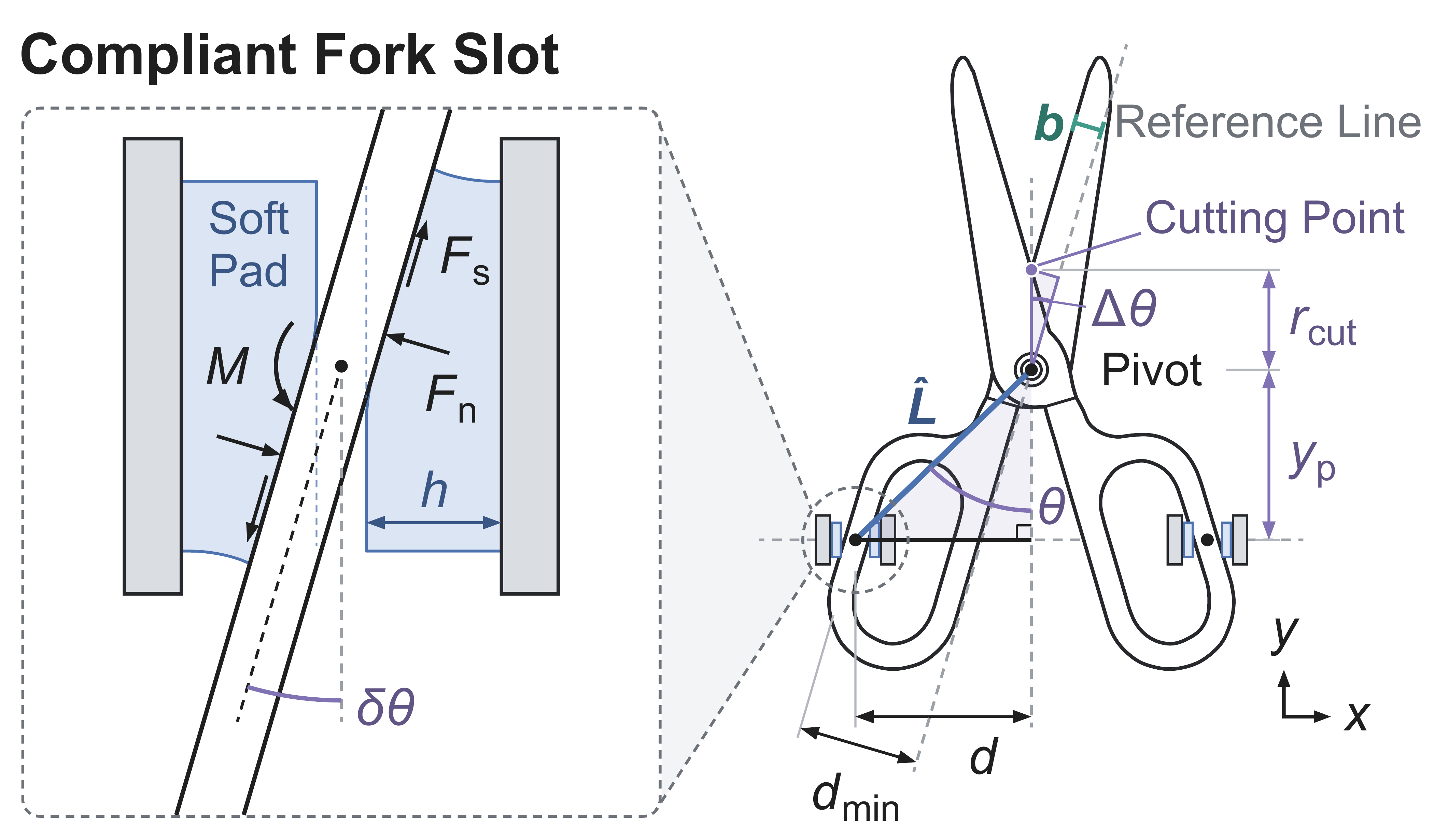}
    \caption{Fork-slot mechanics and planar hinge geometry. Pad reactions $F_n$ and $F_s$ resist handle turn $\delta\theta$ with moment $M$ (left). Quantities $d$, $d_{\min}$, $\hat{L}$, and $b$ locate the cutting point (right).}
    \label{fig:pivot_geometry}
\end{figure}

The compliant fork slots engage only the tool handles, leaving the pivot and jaws unconstrained. Each slot straddles one ring wall on scissors (Fig.~\ref{fig:Cover}) or clamps straight pliers handles between the same four pad faces, so linear finger translation opens and closes the tool (Fig.~\ref{fig:Structure}(c)).

Under left-right symmetry and non-slip pad friction, each handle rotates at a constant grasp-specific length $L$ (estimated as $\hat{L}$ in Section~\ref{sec:pivot}) while the free pivot slides along the centerline. With angle $\theta \in (0, \pi/2)$ from the centerline to the pivot-to-slot segment (Fig.~\ref{fig:pivot_geometry}, right), $d = L\sin\theta$ and pivot distance $y_p = L\cos\theta = \sqrt{L^2 - d^2}$, giving
\begin{equation}
    \frac{\mathrm{d}\theta}{\mathrm{d}d}=\frac{1}{L\cos\theta}=\frac{1}{y_p}.
    \label{eq:grasp_kinematics}
\end{equation}
A small half-width step $\Delta d$ from preloaded width $d_0$ therefore rotates each rigid handle wall inside its slot by $\delta\theta \approx \Delta d / y_p$.

Opposing soft pads of thickness $h = 4$~mm, confined compression modulus $E_{\mathrm{eff}}$, and shear modulus $G$ accommodate $\delta\theta$ over contact area $l_c \times w_c$. Rotating a handle wall of thickness $t_w$ by $\delta\theta$ under preloaded bilateral contact induces uneven normal compression $\pm (l_c/2)\delta\theta$ and opposing tangential shear $\pm (t_w/2)\delta\theta$. The resulting normal and shear pad reactions $F_n$ and $F_s$ (Fig.~\ref{fig:pivot_geometry}, left) create a restoring moment $M(\delta\theta)$. By virtual work with~\eqref{eq:grasp_kinematics}, both symmetric slots add a motor torque $\Delta\tau_m$ at gear pitch radius $r_g = 17.5$~mm, giving
\begin{equation}
  M(\delta\theta) = \frac{w_c l_c}{h}\!\left(\frac{E_{\mathrm{eff}} l_c^2}{6} + \frac{G t_w^2}{2}\right)\delta\theta,
  \quad
  \Delta\tau_m = \frac{2 r_g}{y_p} M(\delta\theta).
  \label{eq:slot_mechanics}
\end{equation}
In~\eqref{eq:slot_mechanics}, tight rigid slots with high $E_{\mathrm{eff}}$ and $G$ raise $M$ and $\Delta\tau_m$ into binding, whereas gapped slots lose preload and break $d = L\sin\theta$. Low-modulus 30:1 polydimethylsiloxane (PDMS) pads with high-friction 10:1 top coats prevent axial slip at low restoring torque. Across empty closures on T1--T4 (Section~\ref{sec:res_acoustic}), motor torque including drive and pivot friction measured 0.22--0.35~N\,m, bounding $M/y_p = \Delta\tau_m/(2r_g)$ within 6.4--10.1~N per unit versus the 47~N closing force.

\begin{figure}[t]
  \centering
  \includegraphics[width=\linewidth]{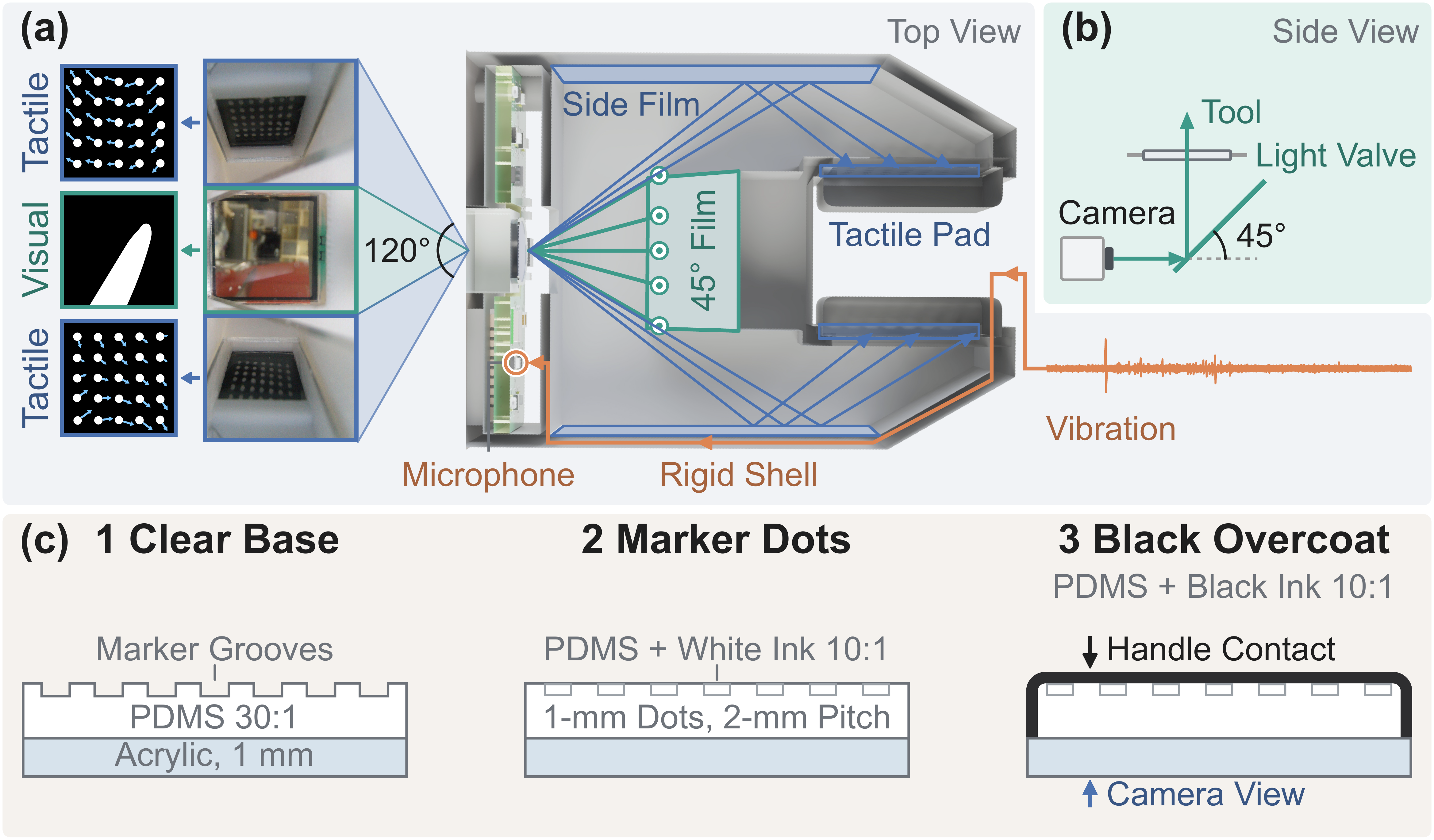}
  \caption{Finger-unit optics, vibration path, and pad molding. (a)~Tri-view split and orange vibration path, with circled dots marking out-of-plane rays. Left tiles show how each band is used, with sketched marker flow on the tactile bands and the tool cut out of the visual band. (b)~Side light-valve path. (c)~Pad molding steps.}
  \label{fig:optical_path}\label{fig:pdms_layers}
\end{figure}

Under non-slip rotation, handle turn $\delta\theta \approx \Delta d / y_p$ shears each pad face by $(t_w/2)\delta\theta$, while uneven compression adds a lateral Poisson bulge that also scales with $\delta\theta$. Rectified markers thus shift in-plane with $\Delta d / y_p$, directly encoding $L$. Wall thickness $t_w$ scales this gain across tools, and preload, large strain, and ring curvature add nonlinearity, so Section~\ref{sec:pivot} regresses $\hat{L}$ from multi-step flow features.

\subsection{Tri-View Optics and Tactile Pads}
\label{sec:finger}

In each finger unit, two side reflective films view the opposing soft pads and a $45^\circ$ film views the tool outward, splitting the camera's $120^\circ$ field of view into three bands at 30~Hz (Fig.~\ref{fig:optical_path}(a)). Fixed homographies rectify the four tactile bands for optical flow, and visual crops identify the tool.

\begin{figure*}[t]
    \centering
    \includegraphics[width=\textwidth]{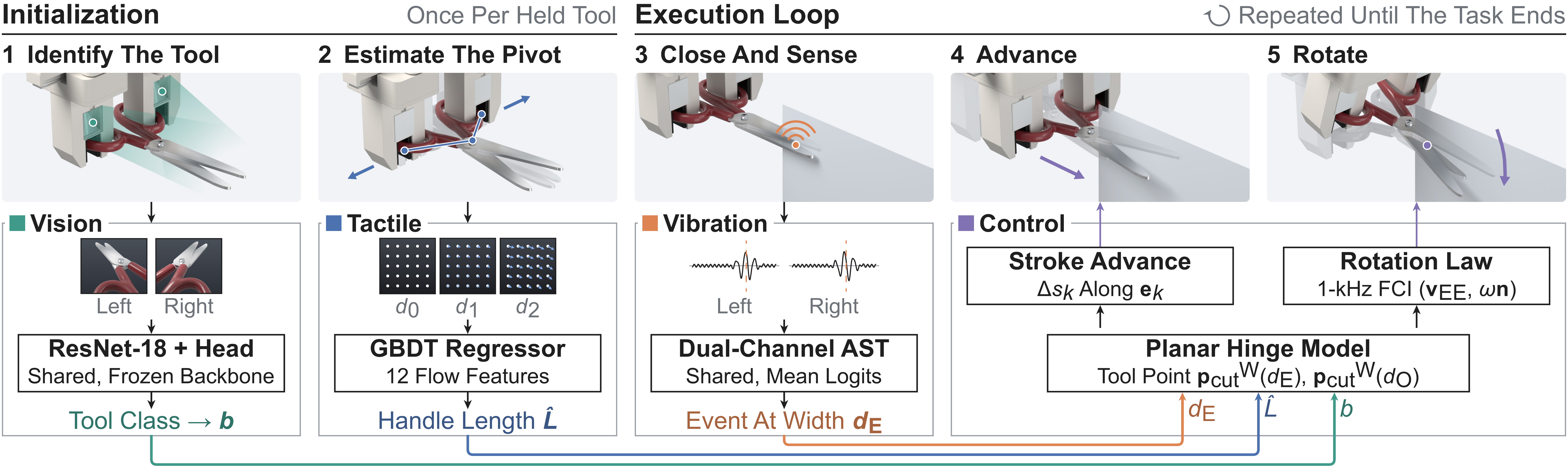}
    \caption{Closed-loop pipeline of ViViTac. Steps 1--2 find $b$ and $\hat{L}$ per grasp, and Steps 3--5 use $d_E$ and $d_O$ for each advance $\Delta s_k$ and turn $\alpha_k$.}
    \label{fig:system_pipeline}
\end{figure*}

Dimmable internal LEDs illuminate the markers. One STM32 board drives the LEDs and front-window light valve by pulse-width modulation (PWM) on USB CDC commands. The workstation switches USB UVC camera focus in step with the valve (Fig.~\ref{fig:control_arch}). The valve stays clear during approach and identification to view the tool (Fig.~\ref{fig:optical_path}(b)), then turns opaque during probing and cutting to block ambient glare.

Each tactile pad is molded in three steps (Fig.~\ref{fig:pdms_layers}(c)). A 4-mm clear 30:1 PDMS base cures on 1-mm acrylic for low $E_{\mathrm{eff}}$ and $G$, and white 10:1 PDMS fills 2-mm-pitch grooves to form flush 1-mm markers. A black 10:1 overcoat seals the grid for high friction, wear resistance, and light blocking.

\subsection{Structure-Borne Vibration Sensing}
\label{sec:acoustic_hw}

Blade cuts transmit elastic vibration pulses through the pivot and handles into both fork-slot shells (Fig.~\ref{fig:optical_path}(a)). Inside each unported, sealed shell, an ICS-43434 I2S microphone soldered to the rigid PCB captures these handle-coupled pulses within the enclosed cavity. The STM32 samples both microphones at 48~kHz over synchronized I2S channels and streams 16-bit audio over the same USB CDC link.

\section{Hinge Perception and Event-Driven Control}
\label{sec:perception}

ViViTac combines three-timescale perception with event-driven control (Fig.~\ref{fig:system_pipeline}). Initialization identifies tool geometry after pickup (Step~1) and estimates handle length $\hat{L}$ once per grasp (Step~2). Each stroke $k$ detects cut width $d_E$ (Step~3) to update advance $\Delta s_k$ (Step~4) and corner turn $\alpha_k$ (Step~5).

\subsection{Tool Identification From the Visual Views}
\label{sec:classification}

To overcome single-view blade occlusion by a near handle wall, both units capture paired $224\times224$ visual crops with clear light valves. A shared, frozen ImageNet-pretrained ResNet-18~\cite{he2016resnet} concatenates two 512-D embeddings for a linear head classifying known tools or empty background. The predicted class retrieves stored blade offset $b$, pivot-to-tip distance $r_{\mathrm{tip}}$, straight-blade bound $d_s$, closed-blade half-width $d_{\min}$, and upper limit $d_{\max}$.

\subsection{Tactile Probing and Planar Hinge Model}
\label{sec:pivot}

With opaque light valves, each opening probe takes three equal steps $d_{\min} \le d_0 < d_1 < d_2 < d_3 \le d_{\max}$ from preloaded half-width $d_0$ (Fig.~\ref{fig:system_pipeline}, Step~2). On each of the four pads $p$, dense inverse search optical flow~\cite{kroeger2016dis} from $d_0$ gives $\bar{m}^{\mathrm{hi}}_{p,i}$, the mean top-25\% contact-zone flow magnitude at step $i \in \{1, 2, 3\}$. Forming $x_{p,i} = \Delta d_i / \bar{m}^{\mathrm{hi}}_{p,i}$ with $\Delta d_i = d_i - d_0$, integrating~\eqref{eq:grasp_kinematics} gives handle turn $\Delta d_i / y_p(\bar{d}_i)$ for $\bar{d}_i \in (d_0, d_i)$. Under non-slip shear, $x_{p,i}$ scales with $y_p(\bar{d}_i) = \sqrt{L^2 - \bar{d}_i^2}$ and rises monotonically with $L$ over comparable spans $[d_0, d_3]$. A gradient-boosted decision tree~\cite{friedman2001gbm} maps the 12 features $\{x_{p,i}\}$ to $\hat{L}$ without tool-identity or explicit $d_0$ input. Closed-loop cutting averages $\hat{L}$ over three probes per grasp (Fig.~\ref{fig:rollout_ablation}(a)).

A planar hinge model maps $(\hat{L}, b, d)$ to the blade plane ($z = 0$) of frame $\{E\}$ fixed to ViViTac (Fig.~\ref{fig:pivot_geometry}, right). Its origin sits midway between the fork-slot centers $(\pm d, 0, 0)$, with $x$ along the rail and $+y$ along the closed centerline toward the pivot. Each straight cutting edge lies at normal offset $b$ toward the centerline from a parallel pivot reference line. Modeling the gripped outer handle flank as parallel to this line places each slot center at distance $d_{\min}$ from it across ring grasps. At handle length $\hat{L}$, this distance fixes angle $\arcsin(d_{\min}/\hat{L})$ to the pivot-to-slot segment at centerline angle $\theta = \arcsin(d/\hat{L})$. The reference line thus tilts from the centerline by $\Delta\theta(d)$, aligns with it at closure ($d = d_{\min}$), and places the blade crossing at $r_{\mathrm{cut}}\sin\Delta\theta = b$. Over $0 < d_{\min} < d_s \le d_{\max} < \hat{L}$, pivot distance $y_p$, blade half-angle $\Delta\theta$, crossing distance $r_{\mathrm{cut}}$, and cutting point $\mathbf{p}_{\mathrm{cut}}^E$ follow from
\begin{equation}
  \begin{aligned}
    y_p(d) &= \sqrt{\hat{L}^{\,2}-d^2},\\
    \Delta\theta(d) &= \arcsin\!\left(d/\hat{L}\right) - \arcsin\!\left(d_{\min}/\hat{L}\right),\\
    r_{\mathrm{cut}}(d) &= b / \sin\Delta\theta(d), \qquad d \in [d_s, d_{\max}],\\
    \mathbf{p}_{\mathrm{cut}}^E(d) &= \left(0,\,y_p(d)+r_{\mathrm{cut}}(d),\,0\right)^{\!\mathsf{T}}.
  \end{aligned}
  \label{eq:hinge_model}
\end{equation}
Here $d_s$ bounds the straight-blade regime with $r_{\mathrm{cut}}(d) \le r_{\mathrm{tip}}$. For $d \in [d_{\min}, d_s)$, where tip curvature slows crossing, $r_{\mathrm{cut}}(d)$ follows a calibrated monotonic curve from $b/\sin\Delta\theta(d_s)$ to $r_{\mathrm{tip}}$ at $d_{\min}$, avoiding the $\Delta\theta = 0$ singularity.

\subsection{Cut Detection From Vibration}
\label{sec:acoustic}

During closure, both 48-kHz vibration streams are resampled to 16~kHz for an AudioSet-pretrained Audio Spectrogram Transformer (AST)~\cite{gong2021ast} with its top four of twelve blocks and binary head fine-tuned on cuts. Every 100~ms, the shared AST takes paired 1.3-s log-mel spectrograms, and averaging both channels' logits before softmax gives cut probability $c_t$. Reaching $c_t \ge \tau$ halts closure, latches encoder half-width $d_E$ (Fig.~\ref{fig:system_pipeline}, Step~3), and applies a 1.5-s refractory window.

\subsection{Event-Driven Advance and Turning}
\label{sec:policy}

Calibrated end-effector kinematics transform $\mathbf{p}_{\mathrm{cut}}^E(d)$ into world cutting point $\mathbf{p}_{\mathrm{cut}}^W(d)$, the tool point in Fig.~\ref{fig:system_pipeline}. After a cut at $d_E$, reopening to $d_O \in [d_s, d_{\max}]$ shifts the blade crossing toward the pivot (Fig.~\ref{fig:system_pipeline}, Step~4). The arm advances along unit stroke direction $\mathbf{e}_k$ by $\Delta s_k$ with overlap $\delta_k$ absorbing pad compression, flank approximation in~\eqref{eq:hinge_model}, and 100-ms stopping overshoot, using a nominal fallback if $\Delta s_k \le 0$. At a corner of angle $\alpha_k$ about sheet normal $\mathbf{n}$, pure wrist rotation would sweep the blades and buckle the sheet. Holding $d_O$ fixed, the arm commands angular velocity $\omega\mathbf{n}$ with $|\omega| \le 0.04$~rad/s about the post-advance turning center $\mathbf{p}_c^W = \mathbf{p}_{\mathrm{cut}}^W(d_O)$ until the turn reaches $\alpha_k$ (Fig.~\ref{fig:system_pipeline}, Step~5). The linear velocity $\mathbf{v}_{\mathrm{EE}}$ at control point $\mathbf{p}_{\mathrm{EE}}^W$ follows
\begin{equation}
  \begin{aligned}
    \Delta s_k &= \mathbf{e}_k^{\mathsf{T}}\!\left(\mathbf{p}_{\mathrm{cut}}^W(d_E)-\mathbf{p}_{\mathrm{cut}}^W(d_O)\right) - \delta_k,\\
    \mathbf{v}_{\mathrm{EE}} &= \omega\mathbf{n} \times \left(\mathbf{p}_{\mathrm{EE}}^W - \mathbf{p}_c^W\right) + \frac{p_{\mathrm{th}}}{2\pi}\,\omega\mathbf{n}.
  \end{aligned}
  \label{eq:control_law}
\end{equation}
Here $\Delta s_k$ uses the pre-advance pose, $\mathbf{e}_{k+1}$ is $\mathbf{e}_k$ rotated by $\alpha_k$ about $\mathbf{n}$, and $p_{\mathrm{th}} = 0$ for cutting. To unscrew a nut of thread pitch $p_{\mathrm{th}}$ with pliers, $\mathbf{n}$ aligns with the fastener axis at closed jaw point $\mathbf{p}_c^W$, producing a helical motion.

\section{Experiments}
\label{sec:experiments}

Component tests evaluate pad durability, visual and tactile calibration on target and unseen tools, and cut detection. Closed-loop tasks test cutting ablations and nut unscrewing.

\subsection{Setup and Tools}
\label{sec:setup}

\begin{figure}[t]
    \centering
    \includegraphics[width=\linewidth]{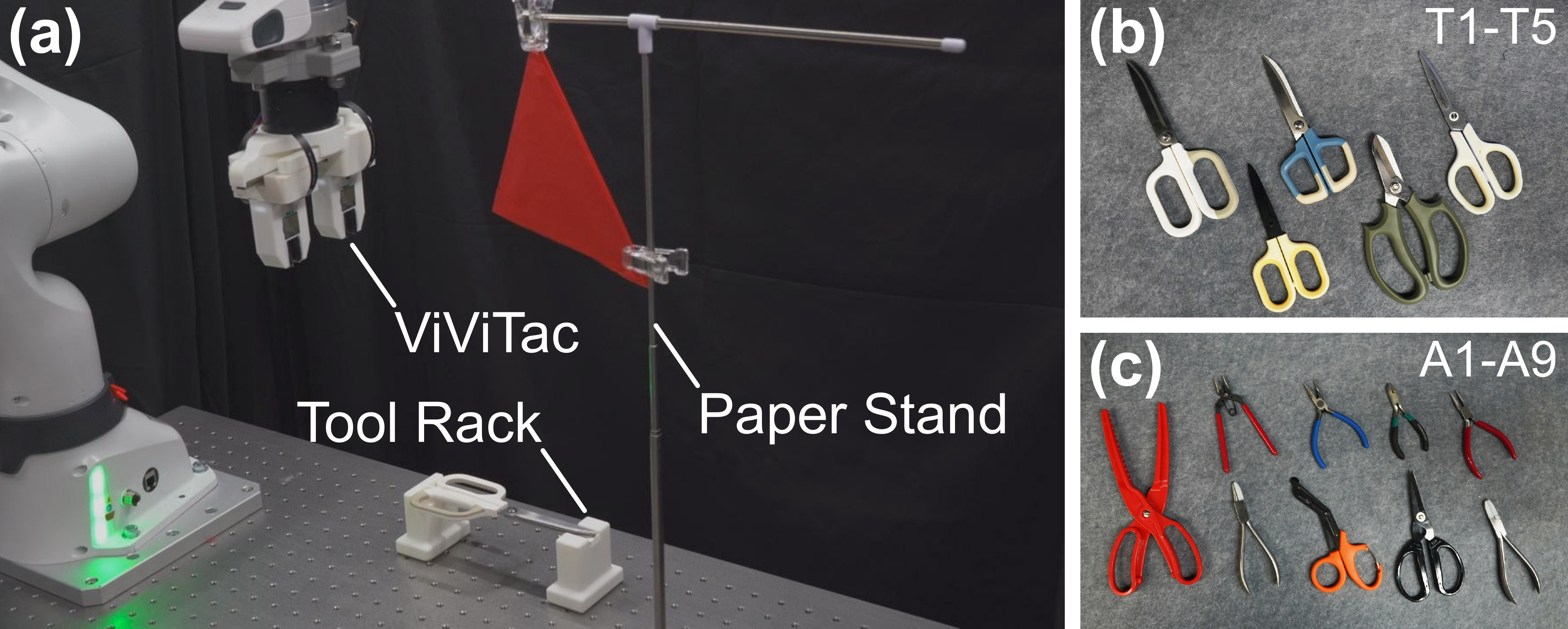}
    \caption{Experimental setup. (a)~ViViTac on the Franka Research~3 arm. (b)~Target scissors T1--T5. (c)~Held-out unseen tools A1--A9.}
    \label{fig:setup}
\end{figure}

ViViTac mounts on a 7-DoF Franka Research~3 arm beside an unfixtured tool rack and a vertical paper stand (Fig.~\ref{fig:setup}(a)). Perception and 1-kHz Franka Control Interface (FCI) Cartesian velocity control run on an RTX~4070 Laptop GPU workstation, driving closures at 5~mm/s and openings at 10~mm/s. Fig.~\ref{fig:setup}(b) shows five closed-ring target scissors, T1--T3 on top and T4--T5 below, with caliper reference lengths of 67.0, 61.6, 78.8, 64.3, and 82.3~mm. Nine unseen tools A1--A9 in Fig.~\ref{fig:setup}(c), with A5 at far left, span 78.7--86.9~mm. They include two closed-ring scissors (A7, A8), six open-handle pliers (A1--A4, A6, A9), and flexible plastic tongs (A5).

All three perception modules train solely on T1--T5 data. The visual classifier uses 2{,}132 paired crops of T1--T5 and empty background (Bg), split per class into 1{,}492 training, 320 validation, and 320 test pairs. The handle-length regressor trains on 1{,}487 opening probes across varied ring grasp positions and finger-unit reassemblies, with three equal 3--5-mm steps per probe. Online tests on A1--A9 sample three equal 1.7--9.3-mm steps across each tool's usable opening. The cut detector fine-tunes on 627 two-channel 1.3-s clips (246 with cuts) and triggers online at $\tau = 0.8$.

\subsection{Tactile Pad Durability}
\label{sec:res_pad_calib}

\begin{figure}[t]
    \centering
    \includegraphics[width=\linewidth]{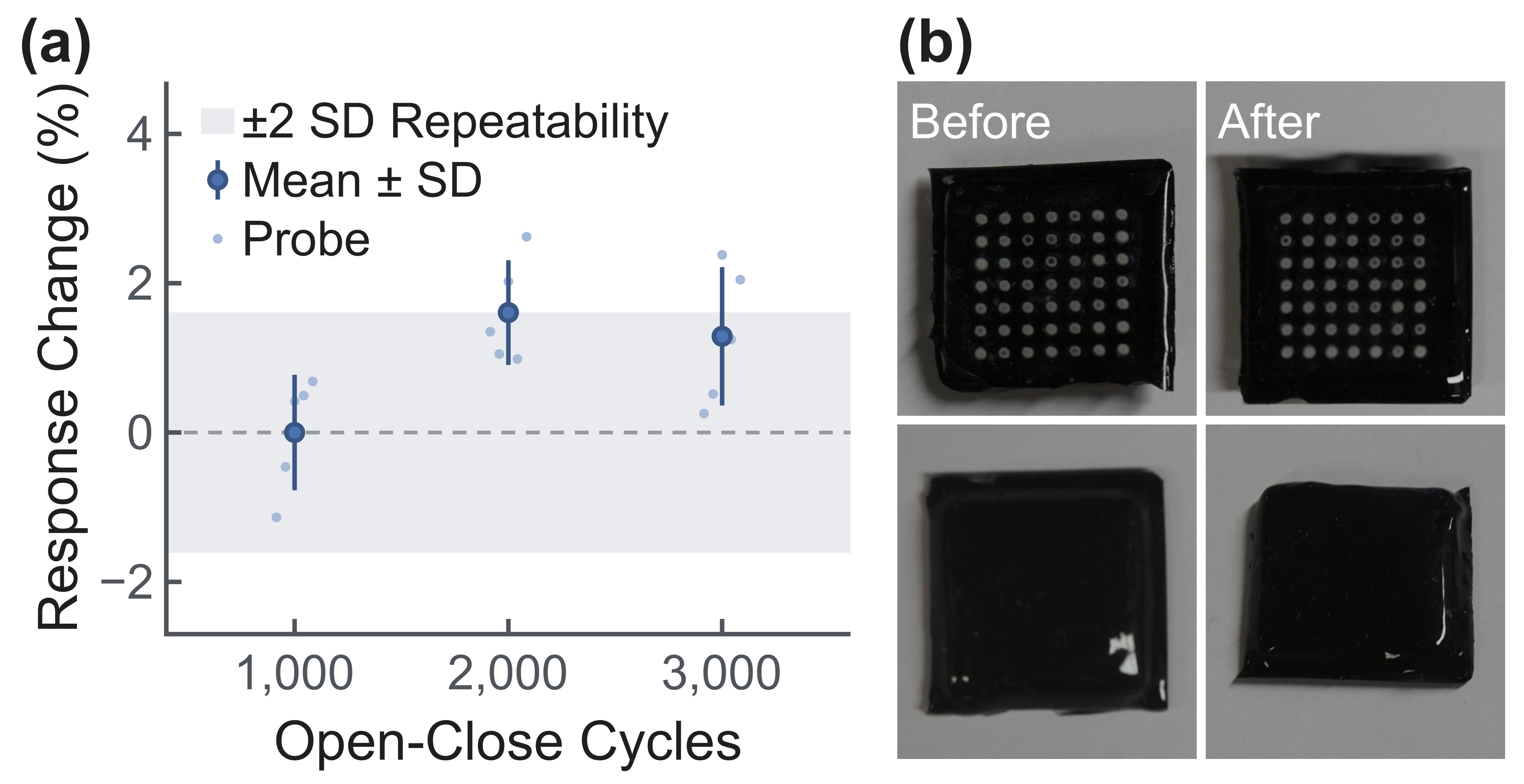}
    \caption{Tactile pad durability. (a)~Marker-flow change relative to 1{,}000 cycles, with probe means, $\pm 1$~SD bars, and a $\pm 2$~SD repeatability band. (b)~Marker (top) and contact (bottom) sides before and after 3{,}000 cycles.}
    \label{fig:pad_calib}
\end{figure}

Cyclic pad compression and shear~\eqref{eq:slot_mechanics} could tear the elastomer or shift its markers. We cycled T1 through 3{,}000 open-close strokes, probing five times at the third opening step every 1{,}000 cycles. Because the 0-cycle probe used visual-mode focus, drift is referenced to the first tactile-focus node at 1{,}000 cycles (Fig.~\ref{fig:pad_calib}(a)). Mean marker flow shifted by 1.6\% at 2{,}000 and 1.3\% at 3{,}000 cycles, not exceeding the $\pm 1.6\%$ two-SD within-node repeatability bound. After 3{,}000 cycles (Fig.~\ref{fig:pad_calib}(b)), only fine scratches appeared while the black coat and marker grid stayed intact, sustaining repeatable probing.

\subsection{In-Grasp Visual and Tactile Calibration}
\label{sec:res_vision}\label{sec:res_tactile}

\begin{figure}[t]
    \centering
    \includegraphics[width=\linewidth]{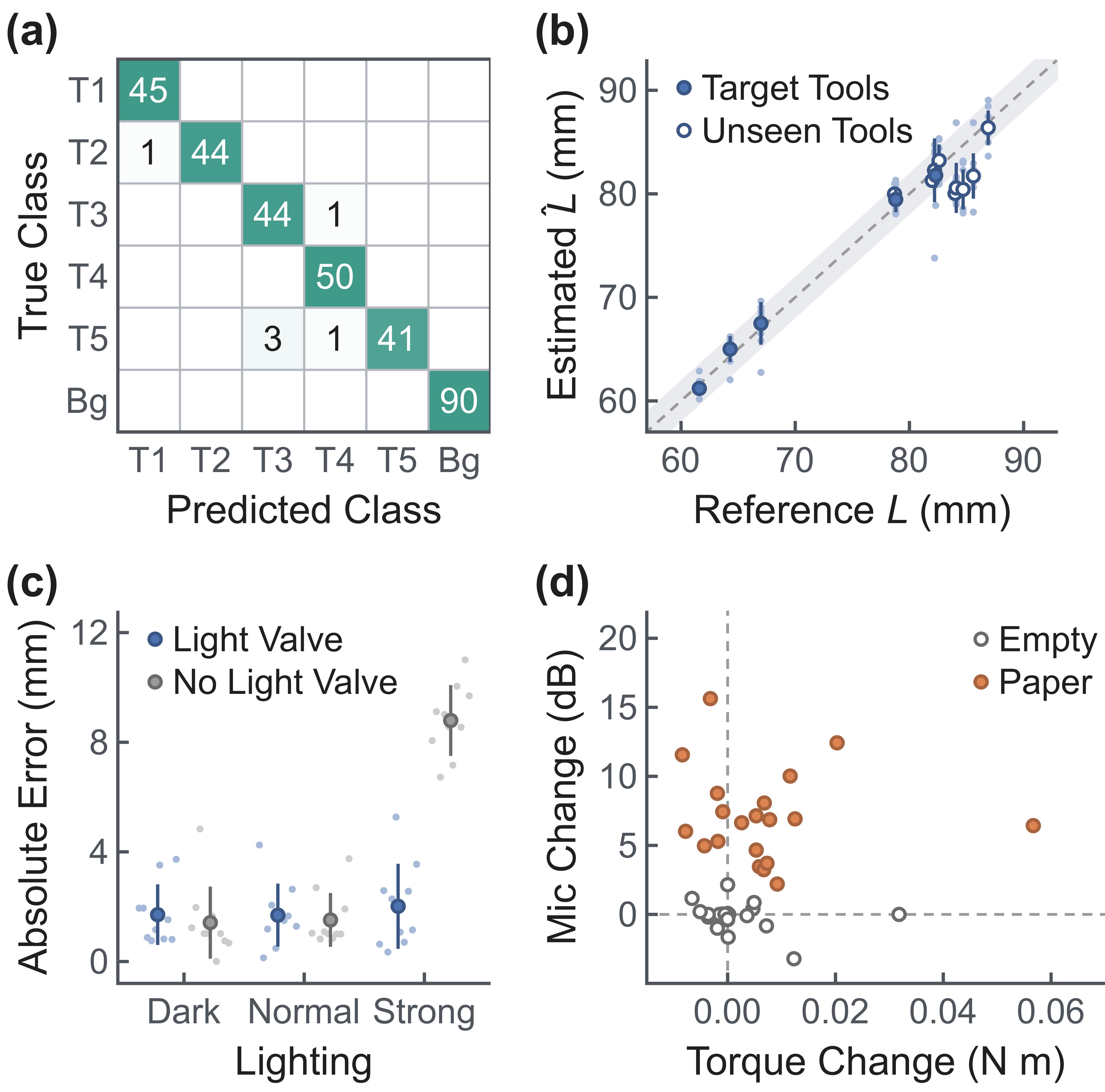}
    \caption{Single-modality validation. (a)~Paired-view confusion matrix (Bg, empty background). (b)~$\hat{L}$ versus caliper reference ($\pm 1$~SD bars, $\pm 2$~mm band). (c)~T1 error with and without light valve. (d)~Torque and microphone (Mic) changes, empty versus tissue (Paper).}
    \label{fig:vision}\label{fig:tactile_accuracy}\label{fig:vibration_channels}
\end{figure}

Single-view classification reached 84.1\% test accuracy from the left view and 92.2\% from the right. Because the near handle wall can hide a narrow blade, false background calls accounted for 30 of 51 left errors and 17 of 25 right errors. Combining paired views raised test accuracy to 98.1\% across the 320 test pairs (314/320), comprising 45--50 pairs per scissor and 90 background pairs (Fig.~\ref{fig:vision}(a)). Bilateral viewing eliminated all false background calls across 230 held-tool pairs and classified every background pair correctly, leaving six cross-scissor confusions (mainly T5 classified as T3).

\begin{figure*}[t]
    \centering
    \includegraphics[width=\textwidth]{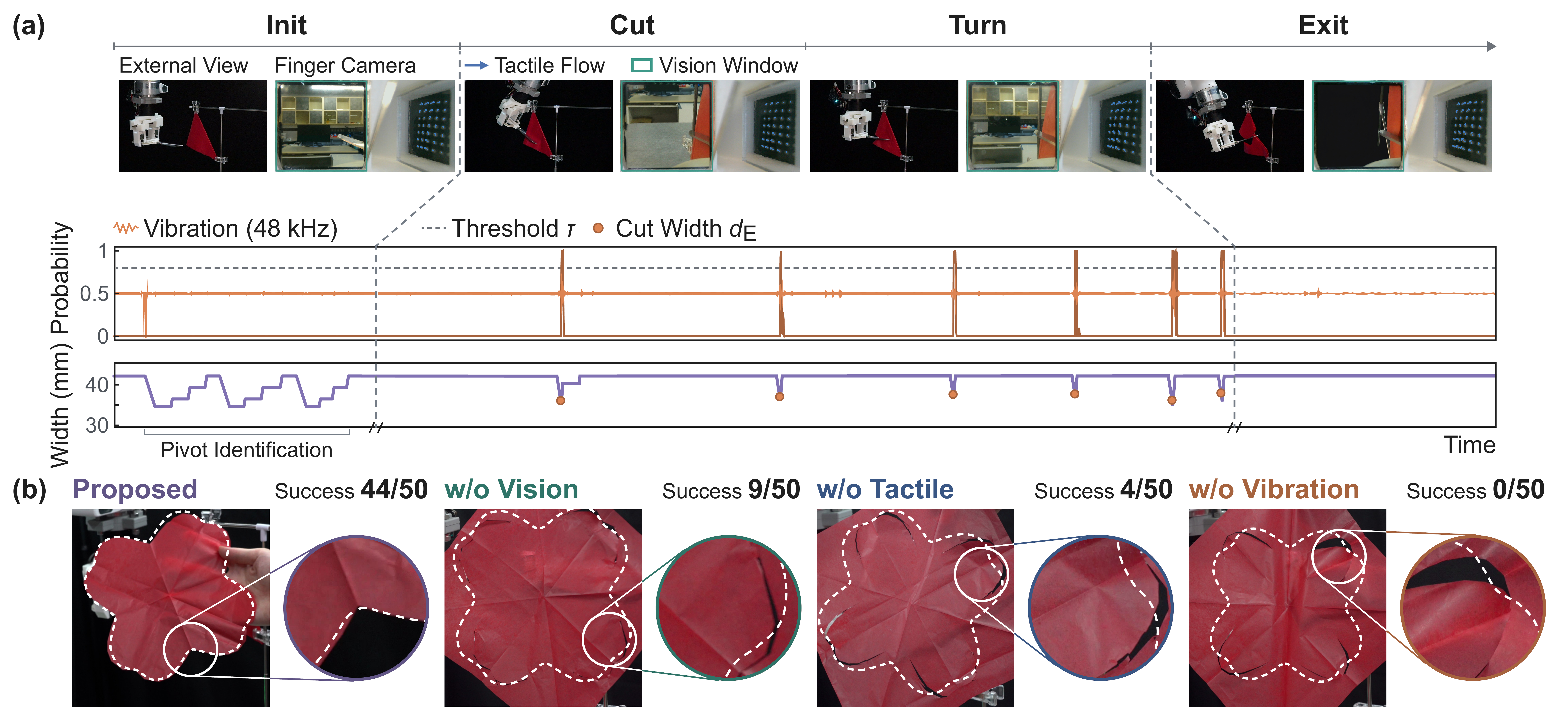}
    \caption{Closed-loop four-leaf cutting of eight-layer paper. (a)~Stage views, tactile flow, vibration, cut probability $c_t$, half-width $d$, and latched $d_E$ along one T1 rollout. (b)~Unfolded cutouts, target outlines, corner close-ups, and 50-trial success counts.}
    \label{fig:rollout_ablation}
\end{figure*}

Across 50 online trials on T1--T5 (filled markers in Fig.~\ref{fig:tactile_accuracy}(b)), tactile probing estimated handle length at 1.11~mm pooled mean absolute error (MAE) and 1.41~mm root-mean-square error (RMSE). Per-tool MAE spanned 0.71--1.69~mm, and 42 trials fell within $\pm 2$~mm of caliper references at slope 0.99 and $R^2 = 0.971$. Across 90 trials on unseen tools A1--A9 (open markers), pooled MAE was 2.55~mm and split by handle morphology. Unseen closed-ring scissors A7 and A8 and shorter pliers A2, A3, and A9 (78.7--82.2~mm) reached 0.71--1.75~mm MAE, with distal T5 training grasps covering the 86.9-mm A8 at 1.36~mm. Conversely, longer open-handle pliers A1, A4, and A6 (84.0--85.6~mm) and plastic tongs A5 (84.1~mm) saturated near 80.0--81.7~mm at 3.97--4.27~mm MAE and $-3.53$ to $-4.27$~mm signed error. Open-shank contact at narrower $d_0$, wider steps, and A5's arm bending shift $\{x_{p,i}\}$ from closed-ring training grasps, returning predictions without explicit $d_0$ input to the training plateau.

Five trials at each of three ring positions on T1, T2, and T5, spanning 61.0--86.0~mm references, verified lever-geometry tracking across regrasps. By~\eqref{eq:grasp_kinematics}, grasping farther from the pivot reduces handle turn per width step, raising mean inverse flow monotonically with $y_p$. Without tool-identity input, $\hat{L}$ tracked caliper shifts with slopes of 1.05 on T1, 1.10 on T2, and 0.85 on T5. Across all 45 trials, probing reached 1.14~mm pooled MAE at 1.17, 1.36, and 0.89~mm on T1, T2, and T5 versus 3.12~mm for per-tool nominal lookup. On T1, $\hat{L}$ gave $64.9\pm0.6$, $68.2\pm1.7$, and $76.1\pm1.6$~mm against 64.2, 68.0, and 75.0~mm references. On a held-out fifth round of 151 sequences trained on the remaining 1{,}336, one-gain analytic scaling gave 8.59~mm MAE and 14.56~mm RMSE by neglecting preload and ring curvature. Three-step regression lowered MAE to 2.78~mm with Ridge, 2.22~mm with radial-basis support vector regression, 1.74~mm with GBDT, 1.69~mm with Extra Trees, and 1.61~mm with Random Forest. Using three steps beat one step on every model and cut GBDT MAE from 2.23 to 1.74~mm. ViViTac deploys GBDT for its lowest RMSE of 2.22~mm and worst-tool MAE of 2.56~mm, versus 2.41 and 3.13~mm for Random Forest.

Under shared camera auto-exposure, switching the front-window light valve opaque shields marker tracking from outside glare (Fig.~\ref{fig:tactile_accuracy}(c)). With the valve opaque on T1, handle-length MAE remained stable across dark (1.71~mm), normal (1.69~mm), and strong ambient light (2.02~mm). Removing the valve left dark (1.42~mm) and normal-light (1.52~mm) accuracy unchanged where internal LEDs dominate. Under strong room light, shared auto-exposure dropped, washing out the markers and raising MAE to 8.79~mm.

\begin{table*}[t]
  \centering
  \caption{Closed-Loop Four-Leaf Cutting on Eight-Layer Paper (50 Trials per Configuration)}
  \label{tab:e2e_tools}
  \footnotesize
  \setlength{\tabcolsep}{3.4pt}
  \renewcommand{\arraystretch}{1.12}
  \begin{tabular}{@{}lcccccccccccc@{}}
    \toprule
     & \multicolumn{2}{c}{T1 ($67.0$~mm)} & \multicolumn{2}{c}{T2 ($61.6$~mm)} & \multicolumn{2}{c}{T3 ($78.8$~mm)} & \multicolumn{2}{c}{T4 ($64.3$~mm)} & \multicolumn{2}{c}{T5 ($82.3$~mm)} & \multicolumn{2}{c}{Pooled (50 Trials)} \\
    \cmidrule(lr){2-3}\cmidrule(lr){4-5}\cmidrule(lr){6-7}\cmidrule(lr){8-9}\cmidrule(lr){10-11}\cmidrule(l){12-13}
    Configuration & Succ. & $\eta$ (\%)$\uparrow$ & Succ. & $\eta$ (\%)$\uparrow$ & Succ. & $\eta$ (\%)$\uparrow$ & Succ. & $\eta$ (\%)$\uparrow$ & Succ. & $\eta$ (\%)$\uparrow$ & Succ. & $\eta$ (\%)$\uparrow$ \\
    \midrule
    w/o Vision & 1/10 & $78.78{\pm}11.41$ & 1/10 & $87.60{\pm}5.72$ & 1/10 & $92.92{\pm}4.55$ & 3/10 & $88.81{\pm}10.07$ & 3/10 & $89.94{\pm}7.78$ & 9/50 & $87.61{\pm}9.30$ \\
    w/o Tactile & 1/10 & $89.73{\pm}6.04$ & 1/10 & $83.83{\pm}8.62$ & 0/10 & $77.58{\pm}10.28$ & 1/10 & $75.49{\pm}10.79$ & 1/10 & $85.08{\pm}9.20$ & 4/50 & $82.34{\pm}10.20$ \\
    w/o Vibration & 0/10 & $84.14{\pm}4.17$ & 0/10 & $79.52{\pm}4.58$ & 0/10 & $75.87{\pm}7.26$ & 0/10 & $85.53{\pm}9.79$ & 0/10 & $82.15{\pm}5.26$ & 0/50 & $81.44{\pm}7.18$ \\
    \midrule
    \textbf{ViViTac} & \textbf{9/10} & $\mathbf{99.38{\pm}1.97}$ & \textbf{8/10} & $\mathbf{98.00{\pm}4.30}$ & \textbf{9/10} & $\mathbf{98.80{\pm}3.79}$ & \textbf{9/10} & $\mathbf{99.27{\pm}2.32}$ & \textbf{9/10} & $\mathbf{98.27{\pm}5.48}$ & \textbf{44/50} & $\mathbf{98.74{\pm}3.68}$ \\
    \bottomrule
  \end{tabular}\\[3pt]
  \parbox{\textwidth}{\footnotesize Succ. reports completed runs of 10 per tool, and $\eta$ gives mean $\pm$ SD progress. Parentheses list reference handle length $L$, and bold marks the best per column.}
\end{table*}

\subsection{Structure-Borne Cut Detection}
\label{sec:res_acoustic}

On T1--T4, we logged vibration, mean torque, and net marker shift over five strokes each across empty, ${\approx}0.05$-mm tissue, and 0.10-mm printer-paper closures. Empty strokes spanned 0.22--0.35~N\,m in mean torque across T1--T4 and set each tool's empty-median baseline. On 0.10-mm printer paper, torque and 2--8~kHz vibration exceeded every same-tool empty stroke by at least 0.03~N\,m and 0.75~dB. For empty versus tissue changes in Fig.~\ref{fig:vibration_channels}(d), pad-restoring torque~\eqref{eq:slot_mechanics} and gear friction masked the tissue load. Tissue torque stayed within the empty range on T3 and T4, rose 0.0004--0.0043~N\,m on T1, and exceeded it in 2/5 T2 closures by 0.0131 and 0.0495~N\,m. Net marker shift lacked a consistent direction, whereas 2--8~kHz vibration exceeded every same-tool empty stroke by at least 1.3~dB.

Online, the AST detector triggered in 49/50 T1--T5 closures on 0.10-mm printer paper, missing once when T4 left the sheet uncut. Additional T1 runs detected 10/10 cuts on 0.05-mm tissue and 10/10 on 0.20-mm double paper, totaling 69/70 cut detections. Empty closures yielded 0/80 false triggers across 50 standard runs and 30 with nearby arm motion, keyboard tapping, or paper shaking. On T1, latched cut width $d_E$ measured $37.8\pm1.4$, $37.9\pm1.0$, and $36.5\pm0.6$~mm on tissue, single paper, and double paper, tracking deeper closure on stiffer stacks.

\subsection{Closed-Loop Cutting and Sensing Ablation}
\label{sec:e2e_results}

Multi-stroke cutting of a four-leaf contour with sharp inner corners in eight-layer folded paper tests three-timescale coordination across sequential advances and turns. Entering from one edge, ViViTac runs the Section~\ref{sec:perception} loop to the far edge, succeeding when the cutout detaches without jamming or tearing. Progress $\eta = (s_{\mathrm{stop}}/s_{\mathrm{edge}}) \times 100\%$, capped at 100\%, measures linear cut distance relative to the exit edge across 10 fresh-sheet, newly grasped trials per scissor T1--T5. Under the same pickups, three ablations fix $b$ to the five-tool mean (w/o Vision), fix $\hat{L}$ to one precalibrated length per tool (w/o Tactile), or stop strokes at fixed per-tool mean $d_E$ (w/o Vibration).

Fig.~\ref{fig:rollout_ablation}(a) traces one complete T1 rollout across time-axis breaks from the initial stepped openings of $d$ for tactile probing to exit. All six cutting strokes halted on vibration-detected cut events at $d_E \in [36.1, 38.0]$~mm to drive each advance and corner turn. Across 50 trials, full ViViTac achieved 88\% success (44/50, with 8/10 on T2 and 9/10 on each other scissor) with pooled progress $\eta = 98.74 \pm 3.68\%$ (Table~\ref{tab:e2e_tools}). All six incomplete runs passed the inner corners and stopped at $\eta \in [83\%, 94\%]$ when the narrow exit margin bent and slipped from the blades.

Each ablation exposes a distinct mechanical failure mode (Table~\ref{tab:e2e_tools} and Fig.~\ref{fig:rollout_ablation}(b), where Proposed denotes full ViViTac). Removing vision or tactile probing lowered success to 18\% (9/50) and 8\% (4/50), respectively. Both modes locate $\mathbf{p}_{\mathrm{cut}}^W$ through~\eqref{eq:hinge_model}, where small blade angles $\Delta\theta$ amplify parameter errors through $1/\sin\Delta\theta$. Errors in $b$ or $\hat{L}$ therefore shift turning center $\mathbf{p}_c^W$ and push the blades laterally into the eight-layer stack, tearing corners into sawtooth edges (Fig.~\ref{fig:rollout_ablation}(b)). An error in $\hat{L}$ shifts $y_p$ and $r_{\mathrm{cut}}$ in the same direction through~\eqref{eq:hinge_model}, whereas an error in $b$ scales $r_{\mathrm{cut}}$ alone. Accordingly, fixing $\hat{L}$ across varying grasps lowered progress more than fixing $b$ ($\eta = 82.34\%$ versus $87.61\%$). Without vibration feedback, stopping at fixed mean $d_E$ gave 0\% success (0/50). Strokes ending before all eight layers severed made the next advance and turn drag uncut paper off the path.

\subsection{Pliers Unscrewing a Nut}
\label{sec:pliers}

\begin{figure}[t]
    \centering
    \includegraphics[width=\linewidth]{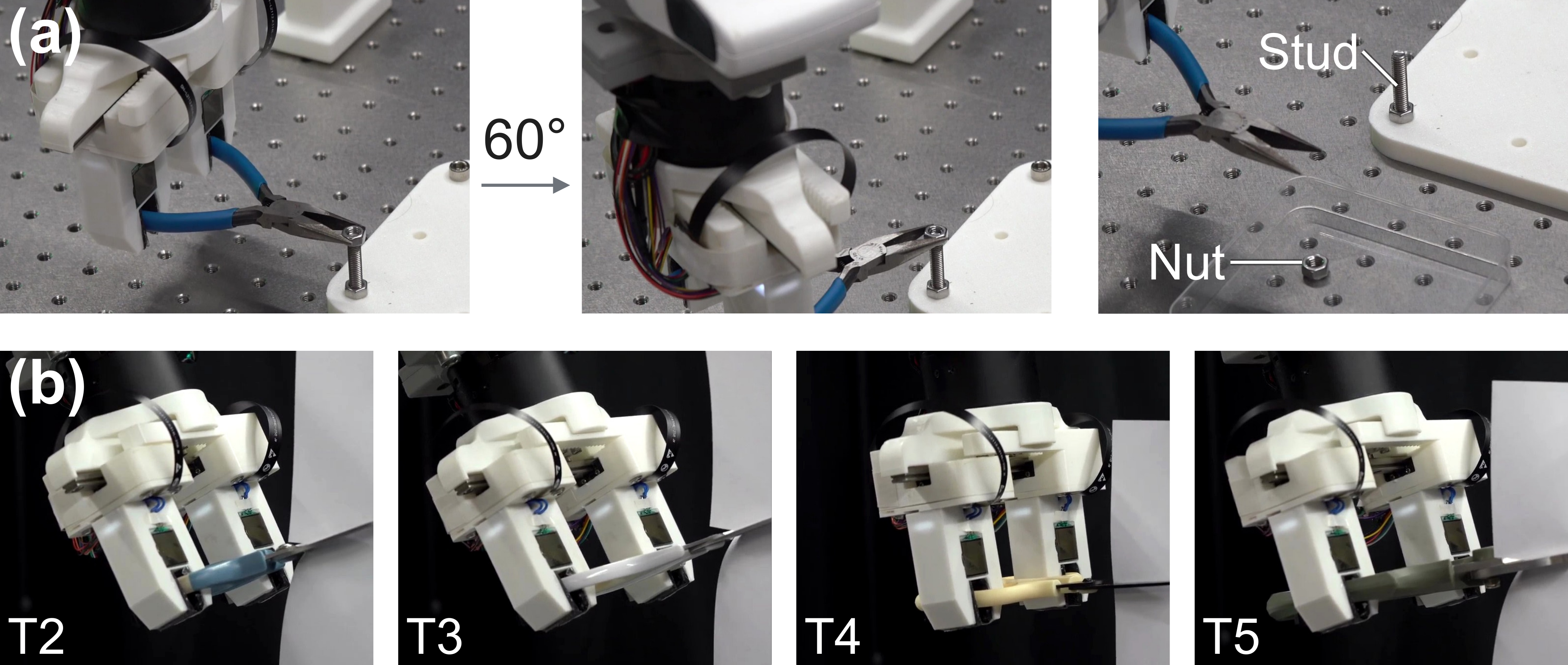}
    \caption{Hinged tools held in the compliant fork slots. (a)~Nut unscrewing with needle-nose pliers at initial grasp, after one $60^\circ$ turn, and after nut removal. (b)~Scissors T2--T5.}
    \label{fig:pliers_nut}
\end{figure}

The pliers task tests whether the same fork slots and rotation law~\eqref{eq:control_law} drive straight-handled tools. Holding unmodified needle-nose pliers between its four pads, ViViTac unscrewed a nut from a 1-mm-pitch vertical stud (Fig.~\ref{fig:pliers_nut}(a)). Each cycle clamped the nut, rotated $60^\circ$ about the stud axis under~\eqref{eq:control_law} with $p_{\mathrm{th}} = 1$~mm upward feed, and reopened to lift, return, and regrasp. Using a preset closed jaw point and operator stud-axis checks at regrasp and release, six turns removed the nut, as shown with the cutting runs in the supplementary video.

Three opening probes after pickup ($\Delta d$ up to 10.0~mm in three equal steps from $d_0 = 25.0$~mm) confirmed repeatable non-slip pad shear on straight shanks. Two-pad mean top-25\% flow $\bar{m}^{\mathrm{hi}}$ reached $0.123\pm0.001$, $0.260\pm0.005$, and $0.441\pm0.003$~mm ($\pm 1$~SD) on the left unit. The right unit reached $0.115\pm0.001$, $0.253\pm0.009$, and $0.379\pm0.017$~mm (3\%--14\% difference). Fork-slot actuation, helical jaw rotation, and repeatable pad shear thus operate on straight-handled pliers alongside closed-ring scissors (Fig.~\ref{fig:pliers_nut}(b)).

\section{Discussion and Conclusion}
\label{sec:conclusion}

This article presented ViViTac, a linear-drive gripper operating unfixtured hinged tools with compliant fork slots and in-finger vision, tactile, and vibration sensing. ViViTac reached 98.1\% test identification accuracy and detected 69/70 cuts with 0/80 false triggers. Tactile probing estimated handle length at 1.11~mm MAE on five scissors, 1.14~mm across varied grasps, and 2.55~mm across nine unseen tools. Closed-loop cutting reached 88\% success across 50 trials versus 0\%--18\% without vision, tactile probing, or vibration, and the same grasp and rotation law drove straight-handled pliers to unscrew a nut.

The system currently assumes stored blade parameters from a known library, given cutting paths, symmetric handles, and open-loop length tests on unseen tools. Training solely on closed-ring scissors without explicit $d_0$ input also underestimated unseen open-handle pliers and plastic tongs longer than 84~mm by about 4~mm. Future work will estimate blade geometry visually, include $(d_0, \Delta d_i)$ when expanding tactile training to open-handle tools, fuse tactile and vibration cues for recovery, and add external vision for path and fastener tracking.

\bibliographystyle{IEEEtran}
\bibliography{refs}
\end{document}